\documentclass{article}

\PassOptionsToPackage{numbers, sort&compress}{natbib}

\usepackage[dblblindworkshop, final]{neurips_2026}
\workshoptitle{ML4Molecules: Agentic Systems for Molecular Sciences}

\usepackage[utf8]{inputenc} 
\usepackage[T1]{fontenc}    
\usepackage{hyperref}       
\usepackage{url}            
\usepackage{booktabs}       
\usepackage{amsfonts}       
\usepackage{nicefrac}       
\usepackage{microtype}      
\usepackage{xcolor}         
\usepackage{amsmath}        
\usepackage{graphicx}       

\title{Learning Dissipative Particle Dynamics \\ without gradient descent}

\author{%
  Maissa Nouicer \\
  Technical University of Munich \\
  \texttt{maissa.nouicer@tum.de} \\
  \And
  Atamert Rahma \\
  Technical University of Munich \\
  \texttt{atamert.rahma@tum.de} \\
  \And
   Maximilian Gollwitzer\\
  Technical University of Munich \\
  \texttt{maximilian.gollwitzer@tum.de} \\
  \And
   Felix Dietrich\\
  Technical University of Munich \\
  \texttt{felix.dietrich@tum.de} \\
}

\begin{document}

\maketitle

\begin{abstract}
Coarse-graining replaces groups of particles with single effective ones, making time and length scales accessible that fine-grained molecular dynamics simulations cannot reach. 
The effective interaction, however, is no longer conservative: modeling it requires a dissipative force and an associated random force by the fluctuation-dissipation relation. Machine-learned force fields that integrate physical laws offer great promise compared to pure black-box approaches in physically consistent modeling. Optimizing network parameters using iterative gradient descent algorithms (e.g., Adam) is, however, often computationally expensive and can lead to slow convergence. 
In this contribution, we build the dissipative DPD structure into a
random feature graph network instead: the force is pairwise, acts
along the line joining the two particles by construction, and splits
into a conservative and a dissipative term.
The hidden weights of the graph network are sampled at random from a data-dependent distribution, instead of using iterative optimization with gradient descent. This allows us to use a single linear system solve to train the final layer weights. 
We evaluate our framework on coarse-grained data generated with LAMMPS and report that training the same architecture with gradient descent is $3.9$× worse on accuracy while being $630$× slower. We further evaluate our method and report that it can reproduce the physics of the reference: its temperature, equilibrium structure, and short-time dynamics.

\end{abstract}

\begin{figure}[h]
  \centering
  \includegraphics[width=\linewidth]{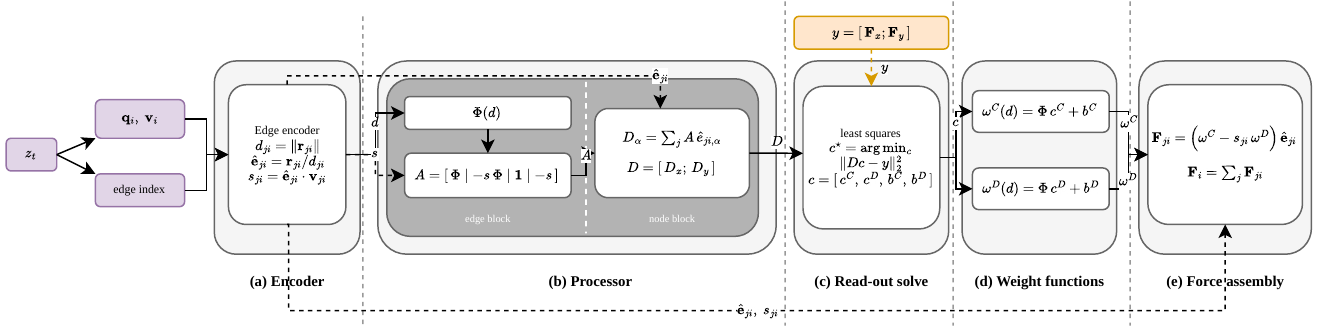}
  \caption{The SWIM-DPD method is illustrated. Each edge carries the separation $d_{ji}$ and
  the relative velocity projected onto the separation direction, $s_{ji}$. One
  sampled feature map $\Phi$ feeds two linear read-outs, the conservative weight function
  $\omega^{C}$ and the dissipative weight function $\omega^{D}$, and the resulting pair
  forces are summed onto particles. 
  The whole fit is one least-squares problem.
  }
  \label{fig:pipeline}
\end{figure}

\clearpage

\section{Introduction}\label{sec:intro}
System identification of dynamical systems from data is a long-standing challenge~\cite{dietrich-scml-2025}. A model that imposes no structure must infer physical laws and symmetries from data alone. Encoding the known structure instead avoids the costs~\cite{bertalan2019learning,greydanus2019,cranmer2020,hernandez-lear-generic-spnn-2021}. 
A relevant class of systems with a well-known general structure is Molecular dynamics, which simulates the motion and interactions of particles over time~\cite{frenkel2023understanding}. This has many important applications, including water purification~\cite{thomas2016computational}, drug discovery~\cite{padhi2021accelerating}, and the analysis of material properties~\cite{nitzke2023phase}. 
Coarse-graining is an important technique that enables large-scale simulations by grouping several particles into a single effective particle and following only those, thereby significantly reducing computational cost~\cite{Español}. The interaction is no longer a simple conservative force: a dissipative force appears, which depends on the relative velocity of a pair, and a random force is added~\cite{Español, Hijon2010}. Dissipative particle dynamics (DPD) incorporates these terms directly into a particle-level model~\cite{hoogerbrugge1992simulating, GrootWarren1997}.
Graph neural networks are a natural choice for learning such particle interactions~\cite{Battaglia2018, SanchezGonzalez2020}, as they can handle systems with no fixed particle ordering and a varying number of neighbors. Recent work has developed DPD-type models that fit conservative and dissipative forces to coarse-grained atomistic data~\cite{jing2024coarse} or learn structure-preserving coarse-grained dynamics from the time evolution of particle trajectories~\cite{hernandez2026data}, both relying on iteratively trained networks. While achieving high accuracies, optimizing network parameters using iterative gradient-descent algorithms has many challenges, such as slow convergence~\cite{jacobs1988increased}, sensitivity to many hyperparameters, and complex non-convex optimization landscapes. Recent random feature methods offer a promising alternative~\cite{Bolager2023}, enabling orders of magnitude faster training and allowing rapid development of physics-informed architectures~\cite{rahma-2024-rfhnn, datar-2026-frozenpinn, Rahma2026}.

In this work, we investigate whether dissipative particle dynamics can be learned without gradient descent and evaluate this on a system with known weight functions. Our key contributions are as follows:
\begin{enumerate}
  \item We introduce a training method for graph networks based on data-driven random features to allow modeling of dissipative particle systems, which extends earlier work \cite{rahma-2024-rfhnn, Rahma2026} that could only model conservative systems.
  \item We parameterize a DPD-hard-constrained model so that it can be trained by sampling random features and solving a single least-squares problem, enabling up to $630\times$ faster training with comparable or better accuracy in the experiments conducted.
  \item We empirically show that the resulting model is thermodynamically consistent: simulated with its own fluctuations restored, it reproduces the reference equilibrium structure and the short-time dynamics.

\end{enumerate}
\section{Method}\label{sec:method}
In this section, we describe the methodology employed, starting with the model architecture and then explaining the random-feature-based training.
The model predicts every pair force as a scalar times the unit vector
between the two particles. The scalar is a weighted sum of random nonlinear features of the
separation, with one set of coefficients for the conservative and one for the
dissipative part. Since only the total force on each particle is observed, the
pair forces are summed onto particles before they are compared with the data.
Since summation is linear in the coefficients, fitting the coefficients is a single least-squares
solve (Figure~\ref{fig:pipeline}). The rest of this section makes each step
precise.

\paragraph{The learning problem:}
DPD~\cite{hoogerbrugge1992simulating,GrootWarren1997}
writes the force exerted by particle $j$ on particle $i$ as three pairwise terms,
$\mathbf{F}_{ji} = \mathbf{F}^{C}_{ji} + \mathbf{F}^{D}_{ji} + \mathbf{F}^{R}_{ji}$, with
\begin{equation}\label{eq:dpd-forces}
\mathbf{F}^{C}_{ji} = \omega^{C}(d_{ji})\,\hat{\mathbf{e}}_{ji},
\qquad
\mathbf{F}^{D}_{ji} = -\,\omega^{D}(d_{ji})
   \left(\hat{\mathbf{e}}_{ji}\cdot\mathbf{v}_{ji}\right)\hat{\mathbf{e}}_{ji},
\qquad
\mathbf{F}^{R}_{ji} = \omega^{R}(d_{ji})\,\xi_{ji}\,\hat{\mathbf{e}}_{ji},
\end{equation}
where $\omega^{C}$, $\omega^{D}$ and $\omega^{R}$ are scalar weight functions of the distance $d_{ji}$ between the two particles, $\hat{\mathbf{e}}_{ji}$ is the unit vector along the separation,
$\mathbf{v}_{ji}$ the relative velocity of the pair, and $\xi_{ji}$ Gaussian
white noise, symmetric in its indices. The dissipative and random forces both
originate from the same eliminated degrees of freedom, so they are not
independent: the first removes energy from the system and the second injects it.
Omitting the noise would cool the system until the particles stop moving. The
balance is expressed by the fluctuation--dissipation
theorem~\cite{EspanolWarren1995},
\begin{equation}\label{eq:fdt}
\omega^{R}(d) = \sqrt{2 k_B T\, \omega^{D}(d)},
\end{equation}
and only this choice reproduces the intended temperature.
Equation~\eqref{eq:fdt} also constrains the dissipative weight function itself: since
$\omega^{R}(d)$ must be real, $\omega^{D}(d) \geq 0$. A negative $\omega^{D}$ would correspond to friction supplying energy to the system, rather than
removing it. We keep these structural constraints and learn only $\omega^{C}$ and
$\omega^{D}$, computing $\omega^{R}$ from~\eqref{eq:fdt}. A conservative force field has
to be paired with a thermostat chosen separately, its friction constant set by
convention rather than by the data. Here, the friction is the learned
$\omega^{D}$, and the only external input is the target temperature, which any
thermostat needs.

\paragraph{Graph and edge features.}
We parameterize the forces with a graph neural network, which acts on a graph
built from each snapshot: The particles are the nodes, and two particles
separated by less than the cutoff $d_c$ are connected by an edge. Separations are minimum-image, and both
directed edges are stored, so $\mathbf{F}_{ij} = -\mathbf{F}_{ji}$ holds by
construction. The particles move, so the graph is rebuilt for every snapshot.
Two edge features are used: the separation $d_{ji}$, and the relative velocity
projected onto the separation direction,
\begin{equation}\label{eq:setup-s}
s_{ji} = \hat{\mathbf{e}}_{ji} \cdot \mathbf{v}_{ji}.
\end{equation}
Both are invariant under translation and rotation of the whole system, so the
invariance of the model follows from the choice of features and does not have to
be learned.

\paragraph{The radial reduction:}
Every force in~\eqref{eq:dpd-forces} is radial, so the pair force is determined
by its projection onto the separation direction,
$g_{ji} = \mathbf{F}_{ji} \cdot \hat{\mathbf{e}}_{ji}$ with
$\mathbf{F}_{ji} = g_{ji}\,\hat{\mathbf{e}}_{ji}$. The direction follows from the
positions, so the only unknown is the signed scalar $g_{ji}$, and the model
approximates a scalar function of two edge features rather than a vector field.
This matters: at a given separation, the pair forces point in all directions, so a
least-squares fit of a vector-valued model returns their average at each
separation, which vanishes in an isotropic system. Taking the direction from
$\hat{\mathbf{e}}_{ji}$ while fitting the scale with least-squares removes this degeneracy, and the prediction is radial by
construction.

\paragraph{Read-out solve:}
A simulation records only the total force on each particle: The
force is decomposed neither into its conservative and dissipative parts, nor
into the pair forces it sums. 
Thus, there are no targets to fit $\omega^{C}$ and $\omega^{D}$
against independently. Only their combination enters the force,
\begin{equation}\label{eq:dpd-g}
g_{ji} \;=\; \omega^{C}(d_{ji}) - s_{ji}\,\omega^{D}(d_{ji}),
\end{equation}
where the random force is left out because it has zero mean and is not learned.
A given separation recurs across many edges with different relative velocities;
$\omega^{C}(d)$ is the same in all of them, while only the dissipative term
varies with $s$, so the fit can distinguish the two contributions.
Both are functions of the same separation, so one feature map $\Phi$ of $K$
nonlinear features is sampled, and each weight function is given its own linear
read-out on it
\begin{equation}\label{eq:dpd-weights}
\omega^{C}(d) = \Phi(d)\,c^{C} + b^{C},
\qquad
\omega^{D}(d) = \Phi(d)\,c^{D}+ b^{D}\,.
\end{equation}
Substituting into~\eqref{eq:dpd-g} shows that $g$ is linear in all four
unknowns. If the pair forces were observed, every edge of every training
snapshot would supply one sample $(d_m, s_m, g_m)$, $m = 1, \dots, M$, and the
read-out would be a single least-squares system over all $M$ samples, covering
both weight functions, with the edge design matrix
\begin{equation}\label{eq:dpd-system}
A = [\,\Phi \mid -s\,\Phi \mid \mathbf{1} \mid -s\,] \in \mathbb{R}^{M \times (2K+2)},
\qquad
c = [\,c^{C},\, c^{D},\, b^{C},\, b^{D}\,] \in \mathbb{R}^{2K+2}.
\end{equation}

This would require knowing each pairwise force, whereas only the total aggregated
force on each particle, $\mathbf{F}_i = \sum_j \mathbf{F}_{ji}$, is observed. 

The radial reduction still holds for each pair force, but not for their sum: its
terms point along different $\hat{\mathbf{e}}_{ji}$, so the total is parallel to
none of them and no projection recovers it. The prediction stays radial pair by
pair, but the target stays a vector, and the unit vectors move into the design
matrix. Substituting the read-outs of~\eqref{eq:dpd-weights} into the force
superposition gives, for each spatial component $\alpha$ of the force on particle $i$,
\begin{equation}\label{eq:node-expansion}
F_{i,\alpha}
= \sum_{j} \Big[\big(\Phi(d_{ji})\,c^{C} + b^{C}\big)
              - s_{ji}\big(\Phi(d_{ji})\,c^{D}+ b^{D}\big)\Big]\,\hat{e}_{ji,\alpha}\,,
\end{equation}
which is still linear in the same four unknowns. Collecting them gives one row
block per component,
\begin{equation}\label{eq:node-design}
D_\alpha =
\Big[\;\textstyle\sum_j \Phi\,\hat{e}_{ji,\alpha}
\;\Big|\; -\sum_j s_{ji}\Phi\,\hat{e}_{ji,\alpha}
\;\Big|\; \sum_j \hat{e}_{ji,\alpha}
\;\Big|\; -\sum_j s_{ji}\hat{e}_{ji,\alpha}\;\Big]\,,
\end{equation}
and the blocks are stacked into a single system $D = [D_x;\, D_y]$,
$y = [F_x;\, F_y]$, $D\,c \approx y$. Each row of the edge design is therefore
multiplied by a component of the unit vector and scattered onto the particle it
acts on.

\paragraph{Sampling the internal weights:}
The hidden weights of $\Phi$ are constructed using data-driven, task-dependent random features. They are sampled with the SWIM
method~\cite{Bolager2023}, which builds them from pairs of data points and then
freezes them. Once the hidden weights are fixed, the model is a linear
combination of $K$ nonlinear features, and only the read-out coefficients remain
unknown, which only require a single convex least-squares solve to train. Which pairs are drawn decides where capacity
goes: the gradient-informed variant of SWIM favors pairs that are close in input
and far apart in output, so that neurons concentrate where the function varies
most. The per-edge force is exactly what node-level supervision
removes, so we use uniform sampling instead: every pair is drawn with equal probability, so the neurons
follow where the data lie, not where the function varies. No learning rate, schedule or stopping criterion is needed. We refer to this fit as SWIM-DPD below.

\section{Experiments}\label{sec:experiments}

\paragraph{Data:}
The data is generated with LAMMPS~\cite{lammps} at
$k_BT = 1$ with cutoff $d_c = 1$. We use two versions of the same
trajectory: the noisy one as generated, and a clean one
in which the random force is suppressed while the dissipative force survives
(See Appendix~\ref{app:setup} for details). Both weight functions are known here.
$\varepsilon_{\omega^{C}}$ and $\varepsilon_{\omega^{D}}$ are their relative
$L^{2}$ errors, which say whether the shape is right, and $\hat{a}$, $\hat{\gamma}$
the best single scale factor for each, which says whether the scale is. The relative error is that of the predicted node forces on the test snapshots.

\paragraph{Protocol:}
The train/test split is drawn once from a fixed seed and reused throughout, so
all methods see the same test snapshots, 90\% 
for training and the remaining for testing. Every
reported number is the mean over the fifteen trials with its standard deviation.
The feature map has twenty neurons in one hidden layer, and the sampling pairs are drawn uniformly, since node-level supervision provides no per-edge target for the
gradient-informed scheme.
Cost is wall-clock training time on the same machine. The code is available at \\
\begin{center}  \url{https://github.com/MAyssa7/sampling-weights-of-graph-networks-for-molecular-dynamics}.
\end{center}
Hardware and software versions are given in Appendix~\ref{app:setup}.

\paragraph{Validation of the architecture:} To validate the proposed parameterisation used by SWIM-DPD and the iteratively trained model, we compare against a baseline conservative model that directly fits the total force without the decomposition into $\omega^C$ and $\omega^D$, which follows the force-matching approach of multiscale coarse-graining~\cite{Izvekov2005}. Training is done by removing the dissipative columns from the design matrix in \eqref{eq:node-design}, so that the model class is a single weight function
and a radial force, $F(d)=\omega(d)\,\hat{\mathbf{e}}_{ji}$. As shown in the "Conservative only" column of Table~\ref{tab:main}, this model consistently achieves errors three orders of magnitude higher than those of SWIM-DPD, validating the proposed decomposition. As expected, the recovery of the ground-truth weight functions is also worse, as the dissipative contribution does not average out exactly at finite sampling, and
the conservative fit absorbs these spurious contributions.
Conversely, the same two-read-out architecture, fitted to the pair forces of a
Lennard-Jones fluid with no dissipation returns a dissipative force of only
about $0.3\%$ of the conservative one, consistent with the underlying conservative dynamics, and
matches the accuracy of the conservative model (Appendix~\ref{app:lj}). 

\subsection{Comparison against iterative optimisation}\label{sec:exp-gd}
To study the effect of the training method, the same model is also trained by gradient descent with AdamW~\cite{loshchilov2019decoupled}. While SWIM trains the hidden layer by sampling and freezing it, gradient descent iteratively updates every weight, including the read-out coefficients; everything else is held fixed. It is trained past convergence, and the time we report is the time to reach within 5\% of its final error, so the accounting favors the gradient-trained model
(Appendix~\ref{app:convergence}).

SWIM-DPD is $3.9$ times more accurate while being $630$ times faster, achieving an error of $2.71\times10^{-4}$
in $0.29$\,s against $1.05\times10^{-3}$ in $183$\,s with AdamW. Compared to the full 2000
epochs, SWIM-DPD is $970$ times faster. The speed-up depends on the target and on the network size, since the cost of the
solve grows with the number of features; Appendix~\ref{app:lj} reports it across
network sizes on a harder target. The margin is larger on the dissipative weight function,
$\varepsilon_{\omega^{D}} = 4.3\times10^{-3}$ against $8.5\times10^{-3}$, than on
the conservative one. Convergence is also erratic: Gradient descent reaches its
plateau at epoch $1298 \pm 366$ depending on the seed, so the budget cannot be
fixed in advance without either wasting computation or stopping early. SWIM-DPD has
no such spread, and there is no need to choose a learning rate, schedule or stopping criterion. We also conduct an ablation study, the details of which are found in (Appendix~\ref{app:depth}), for the number of hidden layers, finding a single hidden layer to be the best configuration for both training methods. 

\subsection{Simulation: Thermodynamic consistency}\label{sec:exp-rollout}
We now evaluate whether the model generates the right
physics rather than only the right instantaneous force. The random force, unlearnable
noise during the fit, is now mandatory so that the system does not freeze. It is
regenerated from the learned $\omega^{D}$ through equation~\eqref{eq:fdt} (Appendix~\ref{app:rollout}). As molecular trajectories are Lyapunov unstable, we compare the statistics of the equilibrium they
sample rather than positions. Two rollouts start from the same state and differ only in the weight
functions, so any difference between them is the error of the fit. The curves are reported as the mean over
5 seeds with a one-standard-deviation band.

\begin{figure}[t]
  \centering
  \includegraphics[width=0.32\linewidth]{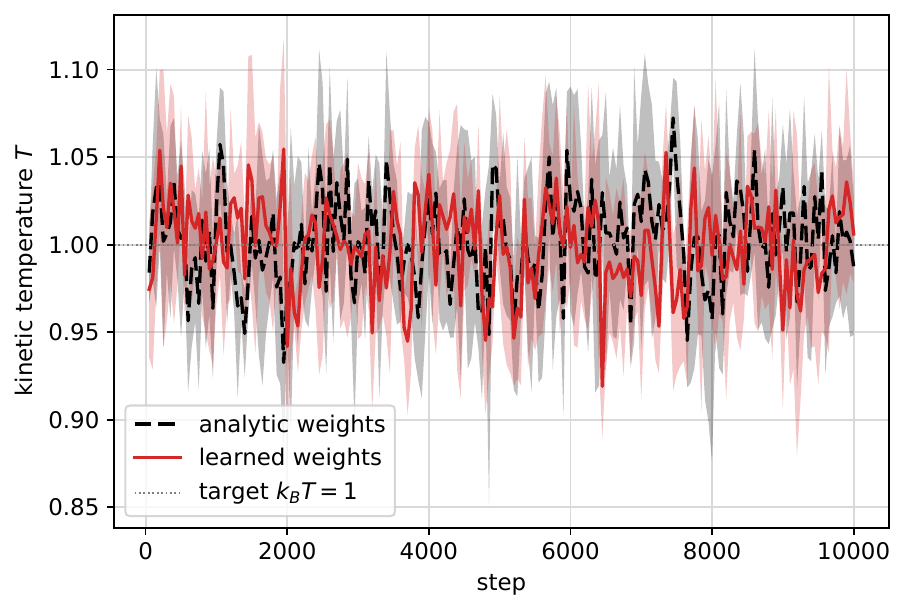}
  \hfill
  \includegraphics[width=0.32\linewidth]{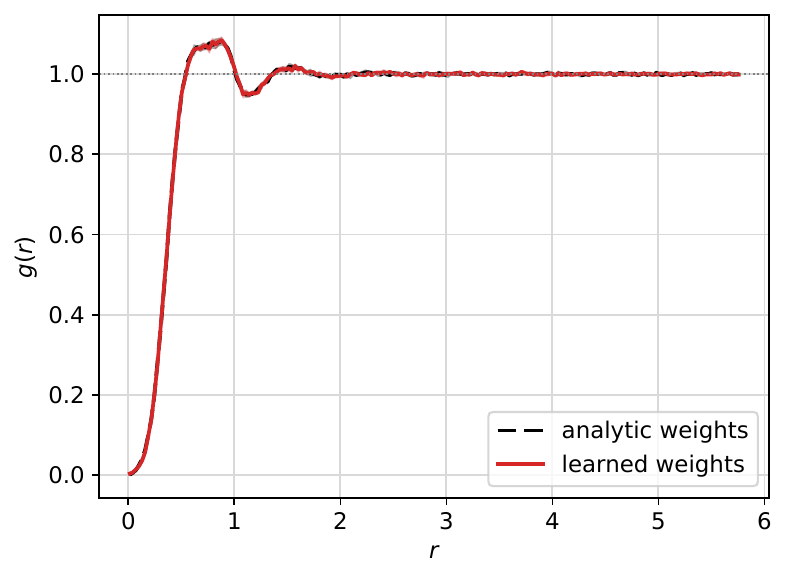}
  \hfill
  \includegraphics[width=0.32\linewidth]{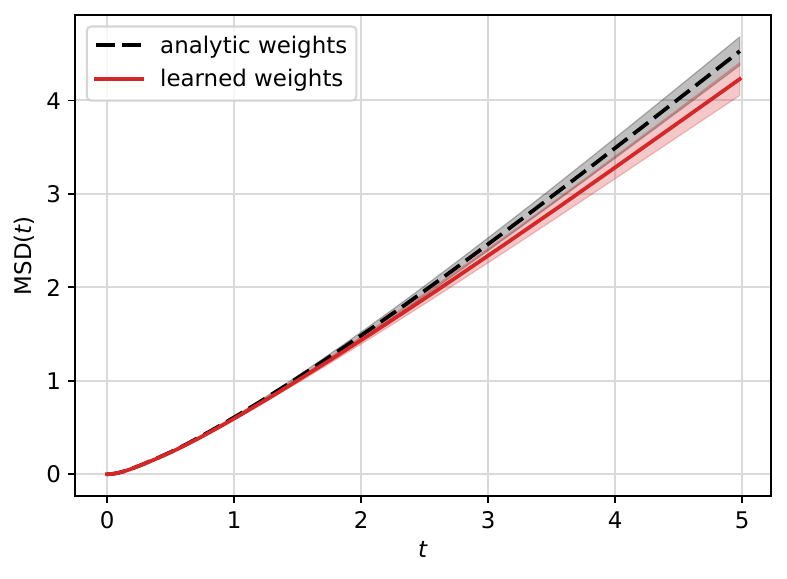}
  \caption{Rollout with the learned weight functions against the analytic ones,
  mean over five noise seeds with a one-standard-deviation band are displayed. Left: the
  kinetic temperature matches the reference in mean and fluctuation width, as the fluctuation-dissipation relation guarantees for any non-negative
  $\omega^{D}$. Middle: the radial distribution function
  lies within the seed band over the whole range. Right: the mean squared
  displacement, the one observable on which the two runs separate.}
  \label{fig:rollout}
\end{figure}

The learned run holds the reference temperature, $\langle T \rangle = 0.9996$
against $1.0024$, and with the same fluctuation amplitude
(Figure~\ref{fig:rollout}, left). Total momentum stays below $7\times10^{-13}$ across the five
seeds, as the pairwise forces require.  Both
confirm thermodynamic consistency: since the random force follows from
$\omega^{D}$ through~\eqref{eq:fdt}, the canonical temperature is obtained for
any non-negative $\omega^{D}$. The conservative weight function is tested by the radial distribution function
(Figure~\ref{fig:rollout}, middle). The learned curve reproduces every feature of
the reference. The learned conservative weight function recovers the
equilibrium structure to within sampling accuracy, whereas the dissipative weight function determines how fast it is reached, which we evaluate from time correlations. The velocity
autocorrelation function, which measures how quickly a particle forgets its
velocity, matches the reference through its decay. The mean squared displacement
sums the velocity correlations over time, and there the two runs separate beyond
$t \approx 3$ (Figure~\ref{fig:rollout}, right): a slightly too-strong friction
that stays hidden in the autocorrelation noise at each point builds up into a
visible gap.

\begin{table}[t]
  \caption{Node-level fits on the clean LAMMPS data, mean $\pm$ standard
  deviation over 15 seeds. The gradient-descent
  time is the time to reach within 5\% of its final error. Removing the
  dissipative read-out costs three orders of magnitude, and sampling the weights
  beats training them on every quantity at a fraction of the cost.}
  \label{tab:main}
  \centering
  \begin{tabular}{lccc}
    \toprule
    & Conservative only & Gradient descent & SWIM-DPD \\
    \midrule
    Relative error                  & $0.3552 \pm 1{\cdot}10^{-5}$ & $1.05\cdot10^{-3} \pm 3{\cdot}10^{-4}$ & $\mathbf{2.71\cdot10^{-4}} \pm 2{\cdot}10^{-4}$ \\
    $\varepsilon_{\omega^{C}}$      & $1.23\cdot10^{-2}$ & $1.00\cdot10^{-3}$ & $\mathbf{2.81\cdot10^{-4}}$ \\
    $\varepsilon_{\omega^{D}}$      & --- & $8.52\cdot10^{-3}$ & $\mathbf{4.31\cdot10^{-3}}$ \\
    $\hat{a}$                       & $25.21 \pm 0.02$ & $24.99 \pm 0.01$ & $\mathbf{25.00} \pm 0.005$ \\
    $\hat{\gamma}$                  & --- & $4.472 \pm 0.013$ & $\mathbf{4.489} \pm 0.009$ \\
    Train time [s]                  & $0.10$ & $183$ & $\mathbf{0.29} \pm 0.04$ \\
    \bottomrule
  \end{tabular}
\end{table}

\section{Conclusion and future work}\label{sec:conclusion}
We present a framework for learning dissipative coarse-grained force fields
with sampled neural networks, without iterative parameter optimization via
backpropagation. Our approach (SWIM-DPD) imposes the structure of dissipative
particle dynamics by architecture, where the hidden weights are sampled from the data, so the fit is one least-squares solve. 
On coarse-grained LAMMPS data, it is $630$ times faster than gradient descent on
the identical architecture and $3.9$ times more accurate. Both weight functions
are recovered from per-particle forces alone, and in a rollout, the learned model reproduces the reference
temperature, the equilibrium structure, and the short-time dynamics.

\textbf{Limitations.}  The dissipative weight function is recovered less accurately than the conservative one:
with the random force in the targets, $\hat{\gamma}$ is underestimated by
thirteen percent (Appendix~\ref{app:parity}), and the rollout is slightly
over-damped, with the mean squared displacement falling below the reference
beyond $t \approx 3$. On the model side, we note that increasing network depth does not improve the accuracy(Appendix~\ref{app:depth}), as also listed in~\cite{Bolager2023}. Moreover, without per-pair forces, the neurons are
placed uniformly rather than where the weight functions vary most
(Appendix~\ref{app:placement}). Finally, most of the training cost lies in the linear solve, which grows with the number of particles and snapshots, so large systems will require HPC resources.

\textbf{Future work.} Beyond the present recovery for an analytic DPD at
a single state point with temporally interleaved frames, the next step is a
genuine coarse-graining task, with weight functions not known in advance, several
state points, and independent trajectories. We also plan a direct comparison with published DPD-learning
methods~\cite{jing2024coarse, hernandez2026data} on shared data. We further intend to extend the method to higher dimensions, then to other forms of DPD, such as energy-conserving DPD (eDPD) or the GENERIC
formulation, which builds thermodynamic consistency into the equations
themselves. On noisy data, the recovery of the dissipative weight function should be
improved. Another important direction is to recover a per-edge signal under node-level supervision, which would enable gradient-informed neuron placement, as discussed in Appendix~\ref{app:placement}. Incorporating the positivity of $\omega^{D}$ into the algorithm as described in Appendix~\ref{app:positivity} did not improve the performance in the conducted experiments and thus merits further investigation. 

\textbf{Broader impacts.} We demonstrate that data-driven construction of random features can significantly outperform the gradient descent optimizer in terms of accuracy and training time. The tremendously increased training speeds we report may also speed up the development of nefarious and even dangerous applications. Similar to all conservative and DPD models, our specific training method is not designed for this purpose. However, specific bad intent as well as significant further development would be required for this to happen. We hope that, instead, our work has a profound positive societal impact in the future, because training such accurate models from data is important in many sciences as well as in engineering – but has been slow up to now, due to the difficulties in training.

\begin{ack}
F.D. acknowledges funding by the German Research Foundation project 468830823, and association to DFG-SPP-229. A.R. is funded by the BMFTR project AutoMD-AI.
\end{ack}

\newpage
\bibliographystyle{plainnat}
\bibliography{bibliography}

\newpage
\appendix

\section{Convergence of the gradient-descent baseline}\label{app:convergence}

Gradient descent is optimized with AdamW, learning rate $10^{-3}$, weight decay
$10^{-5}$, mini-batches of eight snapshots in random order, no learning-rate
schedule, Kaiming-uniform initialization with zero biases, 2000 epochs. The seed controls the initialization and
the batch order. The train/test split is the same fixed one every method uses.
The loss is the mean squared error of the predicted node force, which is the
residual that the least-squares system of~\eqref{eq:node-design} minimizes as
well, so both methods optimise the same objective.

\begin{figure}[h]
  \centering
  \includegraphics[width=0.80\linewidth]{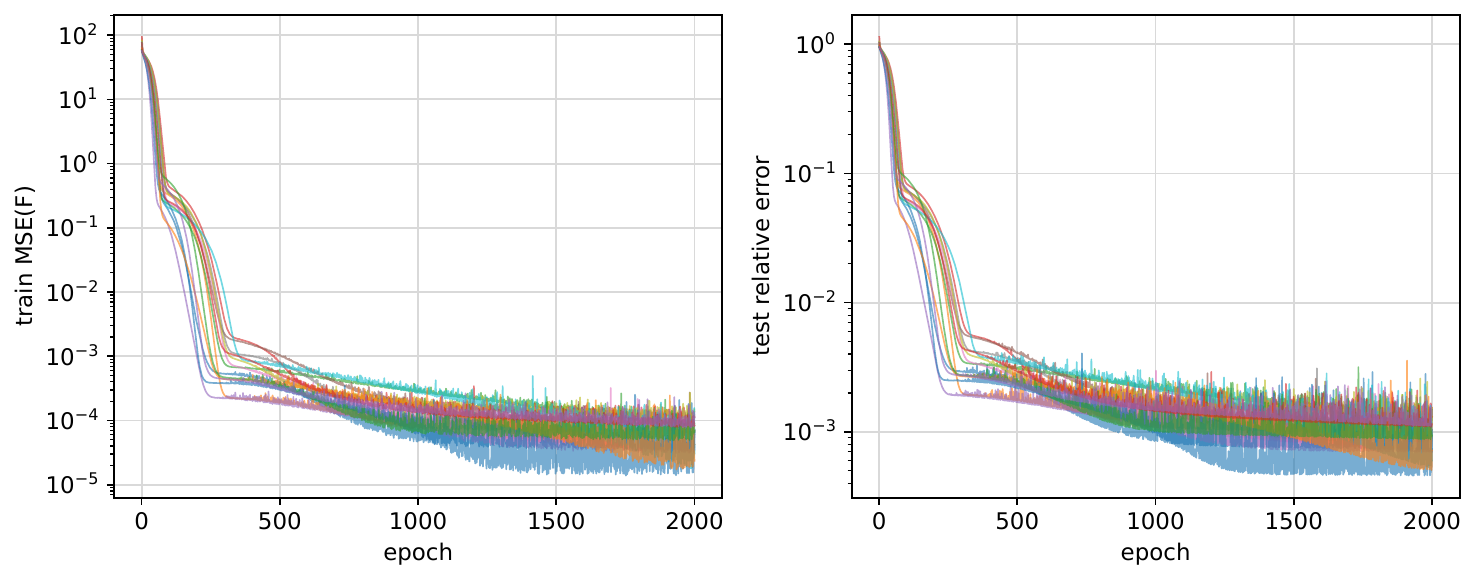}
  \hfill
  \includegraphics[width=0.80\linewidth]{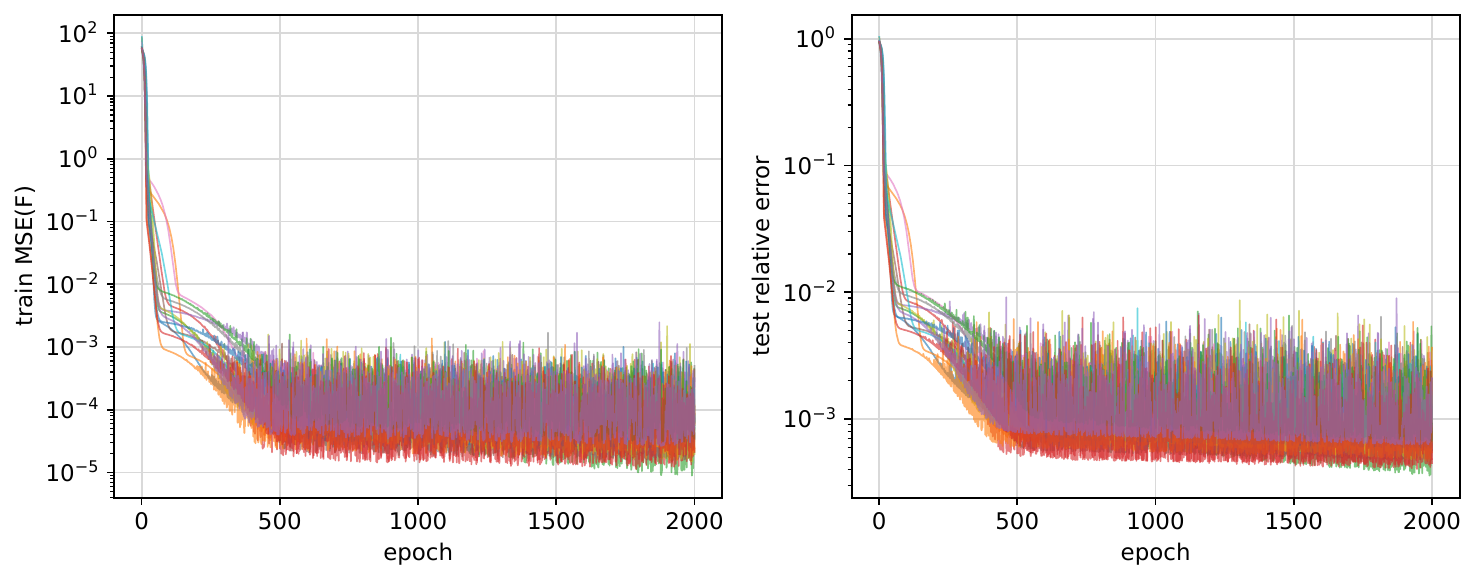}
  \caption{Test relative error against the epoch, fifteen seeds, for one hidden
  layer (top) and two (bottom). The second layer converges roughly an order of
  magnitude faster over the first hundred epochs, but flattens at the same level.}
  \label{fig:convergence}
\end{figure}

Figure~\ref{fig:convergence} shows the test error against the epoch for all
fifteen seeds. The time we report in Table~\ref{tab:main} is the time to reach
within 5\% of the final error, which is reached at epoch $1298 \pm 366$ for one
hidden layer and $722 \pm 476$ for two. The full 2000 epochs take
$281 \pm 13$\,s and $428 \pm 40$\,s respectively; we report the smaller number,
which favours the baseline. The spread on the plateau epoch is the reason a
budget cannot be fixed in advance: the slowest seed needs more than twice as many
epochs as the fastest.

\section{Network depth}\label{app:depth}

Neither method gains from a second hidden layer of twenty neurons on the
coarse-grained data. SWIM is worse with it, $2.18\times10^{-3}$ against
$2.71\times10^{-4}$: only the read-out is solved, so both networks fit the same
number of coefficients, and a second layer can help only by making the features
better, which sampling in the activation space of the first layer does not do
here. Gradient descent does not improve either, $1.13\times10^{-3}$ against
$1.05\times10^{-3}$, a difference well inside its seed spread, which itself
widens from $3\times10^{-4}$ to $9\times10^{-4}$. Both methods are therefore
reported at one hidden layer, which is the best network size for each.

This is a property of the target rather than of the methods. On the
Lennard-Jones system of Appendix~\ref{app:lj}, where the steep repulsive core
makes the force genuinely harder to approximate, gradient descent improves
thirteenfold with a second layer and overtakes. The weight functions
of~\eqref{eq:gw-truth} are a straight line and a parabola, which twenty sampled
features already represent to $2.71\times10^{-4}$, so capacity is not the binding
constraint and adding it changes nothing.

\section{Neuron placement at node level}\label{app:placement}

SWIM places a neuron from a pair of data points and the difference of the target
between them, so it needs an output value on each edge. Node-level supervision
provides none. The scheme can still be approximated by broadcasting the norm of
the per-particle force to the edges pointing at that particle, and the result is
worse on every quantity (Table~\ref{tab:placement}). The reason is that the
broadcast quantity carries no information about the separation: the sample
correlation between $\lVert \mathbf{F}_i \rVert$ and $d_{ji}$ over the training
edges is $-0.02$. Neurons are then placed by a signal unrelated to the function
being approximated, which is worse than placing them uniformly.  Every candidate pair is equally likely, so capacity is allocated according to where the data lies, without reference to the function being approximated.

\begin{table}
  \caption{Neuron placement on the clean data, mean over 15 seeds. Uniform
  placement is used throughout the paper; approximating the gradient-informed
  scheme with a broadcast node force costs a factor of thirty on the force error
  and a factor of sixteen on the dissipative weight function.}
  \label{tab:placement}
  \centering
  \begin{tabular}{lccccc}
    \toprule
    Placement & Relative error & $\varepsilon_{\omega^{C}}$ & $\varepsilon_{\omega^{D}}$ & $\hat{a}$ & $\hat{\gamma}$ \\
    \midrule
    Uniform            & $\mathbf{2.71\cdot10^{-4}}$ & $2.81\cdot10^{-4}$ & $\mathbf{4.31\cdot10^{-3}}$ & $25.00$ & $\mathbf{4.489}$ \\
    Gradient-informed  & $8.24\cdot10^{-3}$ & $1.22\cdot10^{-3}$ & $6.77\cdot10^{-2}$ & $25.00$ & $4.264$ \\
    \bottomrule
  \end{tabular}
\end{table}

\section{Positivity of the dissipative weight function}\label{app:positivity}

Two routes enforce $\omega^{D} \geq 0$. Bounding the read-out coefficients below
at zero keeps the problem linear, but needs non-negative features, so the trunk
must use a non-negative activation function, and the optimization problem must be solved with inequality constraints. Reparametrising
$\omega^{D} = \mathrm{softplus}(z^{D})$ is positive for any coefficients and needs
no such change, but it is not linear in $z^{D}$, so it is unavailable to the solve;
recovering it requires isolating a per-edge quantity from the residual, which
node-level targets do not provide.

In our experiments, this was not necessary. The unconstrained solve already returns
$\omega^{D} \geq 0$ everywhere, with a minimum of $1.5\times10^{-4}$, and
imposing the bound instead increased the error on the force by about two orders of magnitude
(Table~\ref{tab:positivity}). Part of that degradation seems to be caused by the ReLU trunk rather than the
constraint itself: the unconstrained solve on the same ReLU features already
degrades to $3.16\times10^{-3}$. Smooth non-negative alternatives to ReLU (such as softplus) in the trunk remain to be investigated.

Gradient descent can take the softplus at any level of supervision, and there it
is not free either: trained with it, $\hat{\gamma} = 4.185 \pm 0.011$ against
$4.472 \pm 0.013$ without, on the same data and the same optimizer.

\begin{table}
  \caption{Enforcing $\omega^{D} \geq 0$ on the clean data, mean over 15 seeds.
  The constraint is unnecessary here, and imposing it costs accuracy on the
  quantity it constrains.}
  \label{tab:positivity}
  \centering
  \begin{tabular}{lccccc}
    \toprule
    & Relative error & $\varepsilon_{\omega^{C}}$ & $\varepsilon_{\omega^{D}}$ & $\hat{\gamma}$ & Time [s] \\
    \midrule
    Unconstrained, smooth trunk & $\mathbf{2.71\cdot10^{-4}}$ & $2.81\cdot10^{-4}$ & $\mathbf{4.31\cdot10^{-3}}$ & $\mathbf{4.489}$ & $\mathbf{0.29}$ \\
    Unconstrained, ReLU trunk   & $3.16\cdot10^{-3}$ & $3.85\cdot10^{-4}$ & $3.72\cdot10^{-2}$ & $4.382$ & $0.20$ \\
    Bounded coefficients (ReLU) & $1.31\cdot10^{-2}$ & $6.82\cdot10^{-4}$ & $1.21\cdot10^{-1}$ & $4.045$ & $0.66$ \\
    \bottomrule
  \end{tabular}
\end{table}

\section{Recovered weight functions and fit diagnostics}\label{app:parity}

\begin{figure}
  \centering
  \includegraphics[width=0.85\linewidth]{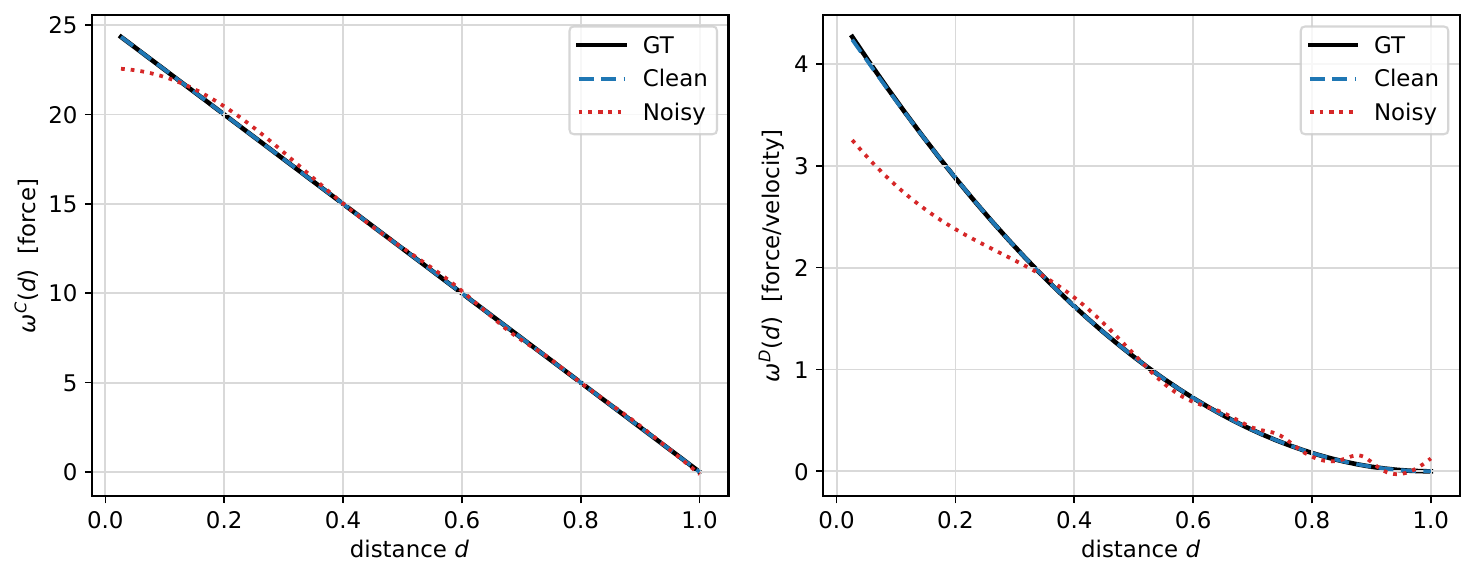}
  \caption{The learned weight functions against the Groot--Warren truth, median
  trial. Left: the conservative weight function. Right: the dissipative weight function. Both are
  recovered from per-particle forces alone; the dissipative weight function suffers more
  under noise, and mostly at small separations.}
  \label{fig:recovery}
\end{figure}

Figure~\ref{fig:recovery} shows the two learned weight functions against the
Groot--Warren truth for the median trial. Nothing about their linear and
quadratic forms enters the fit, yet both come out. On the clean data the fitted
curves lie on the truth over the whole range. On the noisy data, both weight functions deviate below
$d \approx 0.35$,  $\omega^{D}$ considerably underestimated: at small separations few pairs contribute and the random force
dominates the signal, which is where the thirteen percent loss in $\hat{\gamma}$
reported in Section~\ref{sec:exp-gd} comes from.

\begin{figure}
  \centering
  \includegraphics[width=0.5\linewidth]{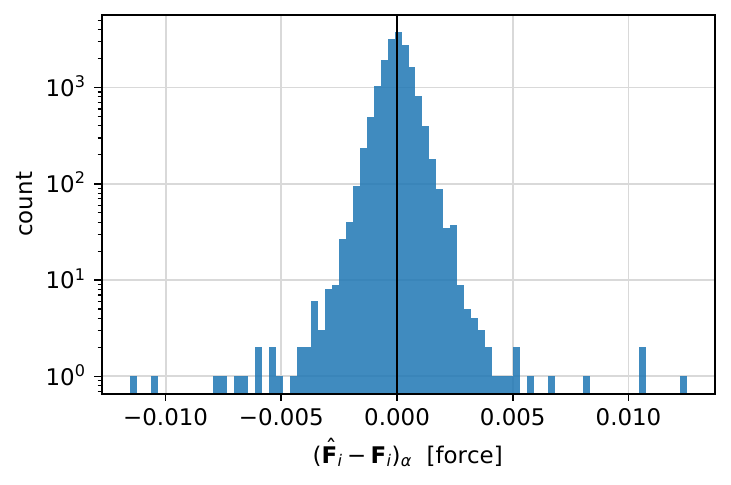}
  \caption{Residuals of the predicted node-force components on all test
  snapshots, clean data, representative trial. The
  relative error of this trial is $9.2\times10^{-5}$; the mean over all trials is given in Table~\ref{tab:main}.}
  \label{fig:resid}
\end{figure}

Figure~\ref{fig:resid} shows the residuals of the predicted node-force
components over all held-out snapshots. They are centred at zero and symmetric,
with a standard deviation of $7.1\times10^{-4}$, four orders of magnitude below
the spread of the forces themselves; the largest residual stays below $0.2\%$ of
that spread, so the fit does not fail on a subset of the particles.

We also evaluate the weight functions recovered by SWIM-DPD in the presence of thermal noise. Each target is
$\mathbf{F}_i = \mathbf{F}_i^{C} + \mathbf{F}_i^{D} + \mathbf{F}_i^{R}$, and the
model represents only the first two terms. The random force sets a floor:
$\lVert \mathbf{F}^{R} \rVert / \lVert \mathbf{F} \rVert = 0.9371$ on the test
split, and the fit reaches $0.9371$. The relative error on this data is the noise
level of the data, not a property of the fit; measured against the deterministic
part alone, the error is $0.035$, and the recovered weight functions are what
should be read instead. Both are recovered. The conservative amplitude comes out
within its seed spread of the true value, $\hat{a} = 24.99 \pm 0.24$. The
dissipative side pays first: $\hat{\gamma} = 3.92 \pm 0.33$ falls thirteen
percent below the truth, where on the clean data it was within a fraction of a
percent.

\section{Rollout details and further observables}\label{app:rollout}

The rollout integrates the same velocity-Verlet scheme for both runs, with
$\Delta t = 0.01$, $10^{4}$ steps, of which the first $2000$ are discarded as
equilibration, and a state recorded every $50$ steps, matching the cadence of the
training dumps. The weight functions are tabulated once on a grid of $4096$
points over $[0, d_c]$ and interpolated in the integration loop; the analytic run
fills the same tables from~\eqref{eq:gw-truth}, so both runs exercise the same
interpolation path and any difference between them is the error of the fit and
not of the implementation. The random force is drawn once per pair, with
amplitude $\sqrt{2 k_B T\, \omega^{D}}$ from the tabulated dissipative weight function, and
applied with opposite sign to the two particles.

The radial distribution function is estimated over the last $200$ recorded
frames, the velocity autocorrelation and the mean squared displacement over a
finely sampled window at the end of the run. Every observable is computed
identically for both runs.

\begin{figure}
  \centering
  \includegraphics[width=0.32\linewidth]{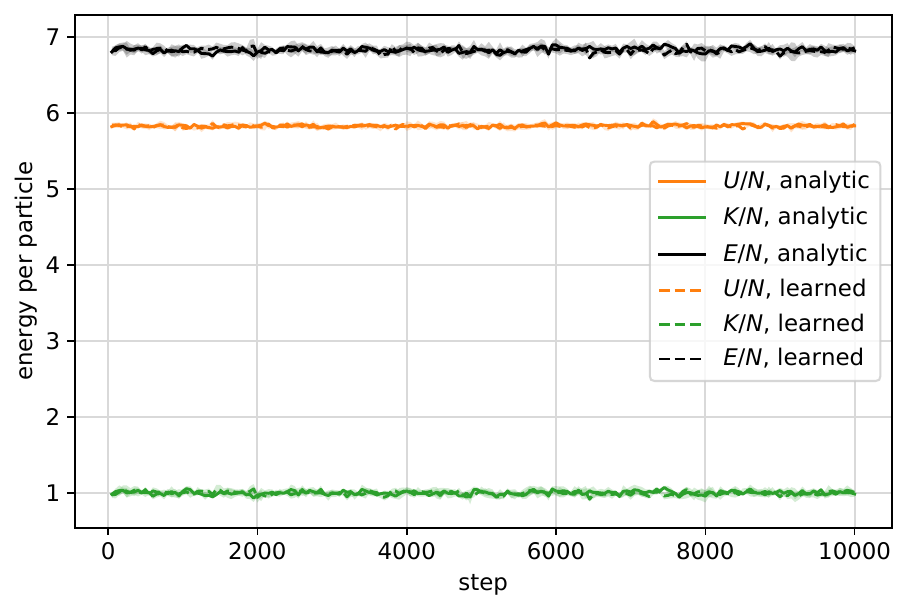}
  \hfill
  \includegraphics[width=0.32\linewidth]{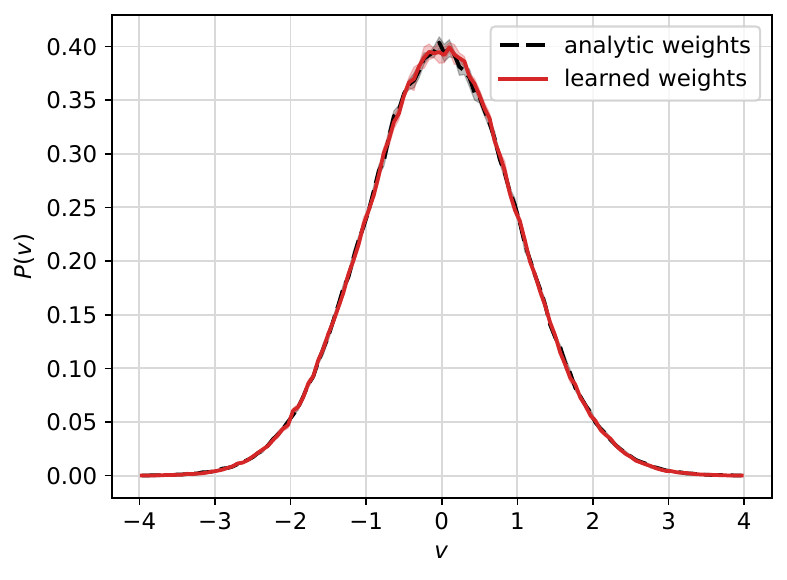}
  \hfill
  \includegraphics[width=0.32\linewidth]{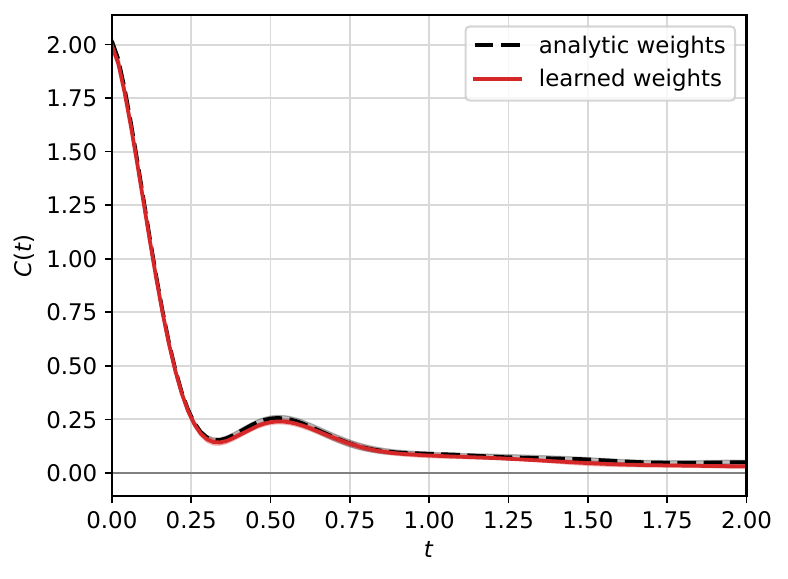}
  \caption{Further rollout observables, mean over five noise seeds with a
  one-standard-deviation band. Left: potential, kinetic and total energy per
  particle over the run, learned dashed on analytic solid. Middle: the velocity
  distribution. Right: the velocity autocorrelation function.}
  \label{fig:rollout-extra}
\end{figure}

Figure~\ref{fig:rollout-extra} gives three observables omitted from the main
text. The energies confirm that both runs equilibrate and stay at the same level:
the potential and kinetic energy per particle are indistinguishable between the
learned and the analytic run over the whole trajectory. The velocity
components are Gaussian with unit variance in both, which is the
Maxwell--Boltzmann form at $k_BT = 1$, and the two distributions overlap over the
whole range: the same fluctuation check as the temperature panel, resolved in
shape rather than in variance alone.  The velocity
autocorrelation follows the reference through the decay, the minimum and the
rebound, and lies slightly under it in the tail beyond $t \approx 0.75$, which is
the pointwise form of the over-damping that the mean squared displacement shows
integrated.

\section{The Lennard-Jones system}\label{app:lj}

Two experiments on a second system support claims made in the main text. Both use
a two-dimensional Lennard-Jones fluid, where the simulation records the force of
each pair, so supervision is at edge level and the target is the projected pair
force $g_{ji}$ of~\eqref{eq:dpd-g} rather than a per-particle sum. The
Lennard-Jones force has a steep repulsive core, so approximating it is a genuine
capacity problem, unlike the straight line and parabola of~\eqref{eq:gw-truth}.

\paragraph{The conservative model: depth and placement.}
The first experiment fits the conservative model, a single weight function
$\omega(d)$ with a radial force, and compares training methods across four
network sizes (Table~\ref{tab:lj}). Here, gradient descent is trained for a fixed budget of 100 epochs. Under this budget, Sampling is faster than gradient descent at
every size, and with either placement, by a factor between ten and forty-five,
and with informed placement, it is also more accurate at every size but one. The exception is the second hidden layer, where gradient
descent improves thirteenfold, from $0.365$ to $0.028$, and overtakes. The
mechanism is the one described in Section~\ref{sec:exp-gd}: only the read-out is
solved, so depth adds no coefficients to the fit, and accuracy has to be bought
with width instead. Where the target is easy enough that capacity is not the
binding constraint, as it is for the coarse-grained weight functions, the effect
disappears.

Placement behaves in the opposite way to Appendix~\ref{app:placement}. A per-edge
signal exists at this level of supervision, so gradient-informed sampling is
available, and it beats uniform placement by a factor of five to eight at every
size, because the force varies steeply over a region that holds few pairs. Which
signal guides the placement, the signed radial force or its magnitude, changes
nothing beyond the seed spread. Informed placement helps when the target is steep
and a per-edge signal exists; neither holds for the coarse-grained data of the
main text, which is why uniform placement is used there.

\paragraph{The dissipative model: no dissipation to find.}
The second experiment fits the two-read-out model of Section~\ref{sec:method},
unchanged, to the same conservative data, with per-pair supervision and gradient-informed placement. The correct answer is
$\omega^{D} \equiv 0$, and the unconstrained solve is the only variant that can
return it without being forced to. It does:
$\lVert \mathbf{F}^{D}\rVert / \lVert \mathbf{F}^{C}\rVert = 3.2\times10^{-3} \pm
1.2\times10^{-3}$, at a relative error of $0.0647$, against $0.0648$ for the
conservative model on the same data at the same width. Fitting two weight
functions instead of one therefore costs nothing when there is nothing to find,
so the dissipative read-out is safe as a default rather than a choice that has to
be justified for each system.
\begin{table}
  \caption{The conservative model on Lennard-Jones data with edge-level
  supervision, relative error and training time, mean over 15 seeds. Gradient descent is trained for a fixed budget of 100 epochs. Sampling is
  faster at every size and more accurate at every size except two hidden layers,
  where gradient descent improves thirteenfold and overtakes, since depth adds no
  coefficients to the solve. Informed placement, available here because per-pair
  forces are recorded, beats uniform placement throughout.}
  \label{tab:lj}
  \centering
  \begin{tabular}{lcccccc}
    \toprule
    & \multicolumn{3}{c}{Relative error} & \multicolumn{3}{c}{Train time [s]} \\
    \cmidrule(r){2-4} \cmidrule(r){5-7}
    & GD & SWIM & SWIM & GD & SWIM & SWIM \\
    Network Size & & informed & uniform & & informed & uniform \\
    \midrule
    $[8]$      & $0.465$ & $\mathbf{0.149}$ & $0.748$ & $13.6$  & $0.37$ & $0.30$ \\
    $[20]$     & $0.365$ & $\mathbf{0.065}$ & $0.557$ & $21.1$  & $0.76$ & $0.68$ \\
    $[20,20]$  & $\mathbf{0.028}$ & $0.065$ & $0.534$ & $54.9$  & $2.97$ & $2.47$ \\
    $[100]$    & $0.316$ & $\mathbf{0.047}$ & $0.378$ & $101.4$ & $9.88$ & $8.77$ \\
    \bottomrule
  \end{tabular}
\end{table}

\section{Data generation and implementation}\label{app:setup}

The weight functions to be learned are
\begin{equation}\label{eq:gw-truth}
  \omega^{C}(d) = 25\,(1-d), \qquad \omega^{D}(d) = 4.5\,(1-d)^{2},
\end{equation}
a straight line and a parabola. The trajectory is produced with LAMMPS using \texttt{pair\_style dpd} with
$a = 25$, $\gamma = 4.5$ and $d_c = 1$, in a square periodic box of side
$L = \sqrt{N/\rho} = 11.55$ holding $N = 400$ particles at $\rho = 3$, integrated
with velocity Verlet at $\Delta t = 0.01$ and $k_BT = 1$. The particles start
from a regular lattice, the first 5000 steps are discarded so that the system
equilibrates before recording begins, and a snapshot is written every 50 steps,
giving 201 frames.

\paragraph{Implementation.}
The train/test split is drawn from a fixed seed, and a second seed, taken from
fifteen fixed values, controls which training pairs the hidden weights are
sampled from in the sampled model, and the initialization and batch order for
gradient descent. All timings are wall-clock on the same machine, an Apple M4
with ten cores and 16~GB of memory. Everything runs on the CPU in double
precision; no GPU is used. The implementation uses Python~3.13.7,
PyTorch~2.10.0 and PyTorch Geometric~2.7.0, and the data is generated with
LAMMPS (22 Jul 2025, Update 4).

\paragraph{Why the clean data is reconstructed rather than simulated.}
Setting $k_BT = 0$ and simulating again is not an option. Without the random
force the dissipative force removes energy until the system comes to rest, so the
trajectory would visit entirely different states and the two datasets would no
longer be comparable. Instead the trajectory is simulated once at $k_BT = 1$, and
LAMMPS then reads the stored frames back and evaluates the forces on them a
second time with $k_BT = 10^{-20}$ in the force law. This second pass integrates
nothing: the positions and velocities are those of the recorded frame, and the
recomputed conservative and dissipative forces are exact functions of that state.
Since the random force enters with amplitude $\sqrt{2 k_B T \gamma}$ while the
friction $\gamma$ and the velocities are untouched, the dissipative force
survives the change and the random force does not. What remains of it scales as
$\sqrt{k_BT}$ and measures $1.56\times10^{-8}$ per particle, which is five orders
of magnitude below the errors reported in the paper, so those errors measure the
model and not residual noise.

\paragraph{Two dumps, and what each contains.}
The per-atom dump gives the total force on each particle, the sum of the
conservative, dissipative and random contributions, and is the supervision used
throughout. The pair dump gives only the conservative part of each pair force,
because \texttt{compute pair/local} evaluates the single-pair function of the
pair style, which for DPD returns the conservative term alone. Per-pair
dissipative forces are therefore not recoverable from the dump, which is what
forces node-level supervision.

\paragraph{Velocity convention.}
The dissipative force depends on the relative velocity, so the velocities used to
build the edge features must be the ones the force was evaluated with. Velocity
Verlet updates positions and velocities at different points in the step, and the
per-atom dump records the velocity at the end of the step. The conversion
therefore takes the half-step velocities, so that the recorded force and the
recorded velocity belong to the same instant. Using the end-of-step velocities
instead decorrelates the projected velocity from the dissipative force, and the
recovered friction collapses towards zero.

\end{document}